\documentclass[conference]{IEEEtran}
\usepackage{times}
\usepackage{graphicx}

\usepackage[numbers]{natbib}
\usepackage{multicol}
\usepackage{xcolor}
\usepackage{amssymb}
\usepackage{amsmath}
\usepackage{booktabs}
\usepackage{multirow}
\usepackage{graphicx}
\allowdisplaybreaks
\usepackage[bookmarks=true]{hyperref}

\begin{document}

\title{Learning to Act from Unified Visual Experience}


\author{
\authorblockN{
Bo Yue$^{1,4*}$,
Wenlve Zhou$^{2*\dagger}$,
Hengyan Liu$^{1,4*}$,
Ruixiang Wang$^{1,4}$,
Yongyi Su$^{2}$,\\
Guanren Qiao$^{1}$,
Shuliang He$^{1}$,
Wei Gao$^{4}$,
Xiaofeng Xing$^{3}$,
Kui Jia$^{1,4}$,
Guiliang Liu$^{1,5\dagger}$
}
\authorblockA{
$^{1}$School of Data Science, The Chinese University of Hong Kong, Shenzhen
\quad
$^{2}$Foshan University\\
$^{3}$South China University of Technology
\quad
$^{4}$DexForce Technology,
\quad
$^{5}$Shenzhen Loop Area Institute.\\
 \texttt{liuguiliang@cuhk.edu.cn, zhouwenlue@fosu.edu.cn}.\\
$^{*}$Equal contribution. Wenlve Zhou led the project.
\quad
$^{\dagger}$Corresponding authors.
}
}


%

\maketitle

\begin{abstract}

While natural language provides a compact interface for task specification, it depends on aligned text annotations and leaves scene-specific geometry and interaction dynamics implicit. Visual inputs, by contrast, naturally capture these cues across execution histories, demonstrations, and future frames; yet existing methods often restrict visual context to a fixed semantic role (e.g., demonstration, execution history, or goal images) or require action-labeled trajectories, fragmenting how heterogeneous experience is accumulated for visuomotor control.
Rather than engineering separate modules per visual role or source, we reframe task and state conditioning around a unified visual interface and hypothesize that supervising target action prediction over it induces interaction representations that transfer across information sources, conditioning roles, and embodiments. We serialize current views and task-relevant visual experience into a sequential \emph{visual experience stream} and propose the Visual Experience Transformer (VET), which combines shared per-frame DINO encoding, causal temporal aggregation, and streaming key--value caching. Preliminary evaluations of our 0.5B VET-Policy across manipulation, perturbation, and memory-oriented benchmarks show promising multi-task competence and early-evidence memory retrieval. Pretraining on VITRA egocentric experience demonstrates representation transfer through both faster downstream adaptation and transfer across policy architectures, while feeding auxiliary depth images through the same visual pathway improves robustness without architectural changes.
\end{abstract}

\IEEEpeerreviewmaketitle

\vspace{-0.08in}
\section{Introduction}
\label{sec:introduction}
\vspace{-0.06in}

\begin{figure*}[t]
    \centering
    \includegraphics[width=\textwidth]{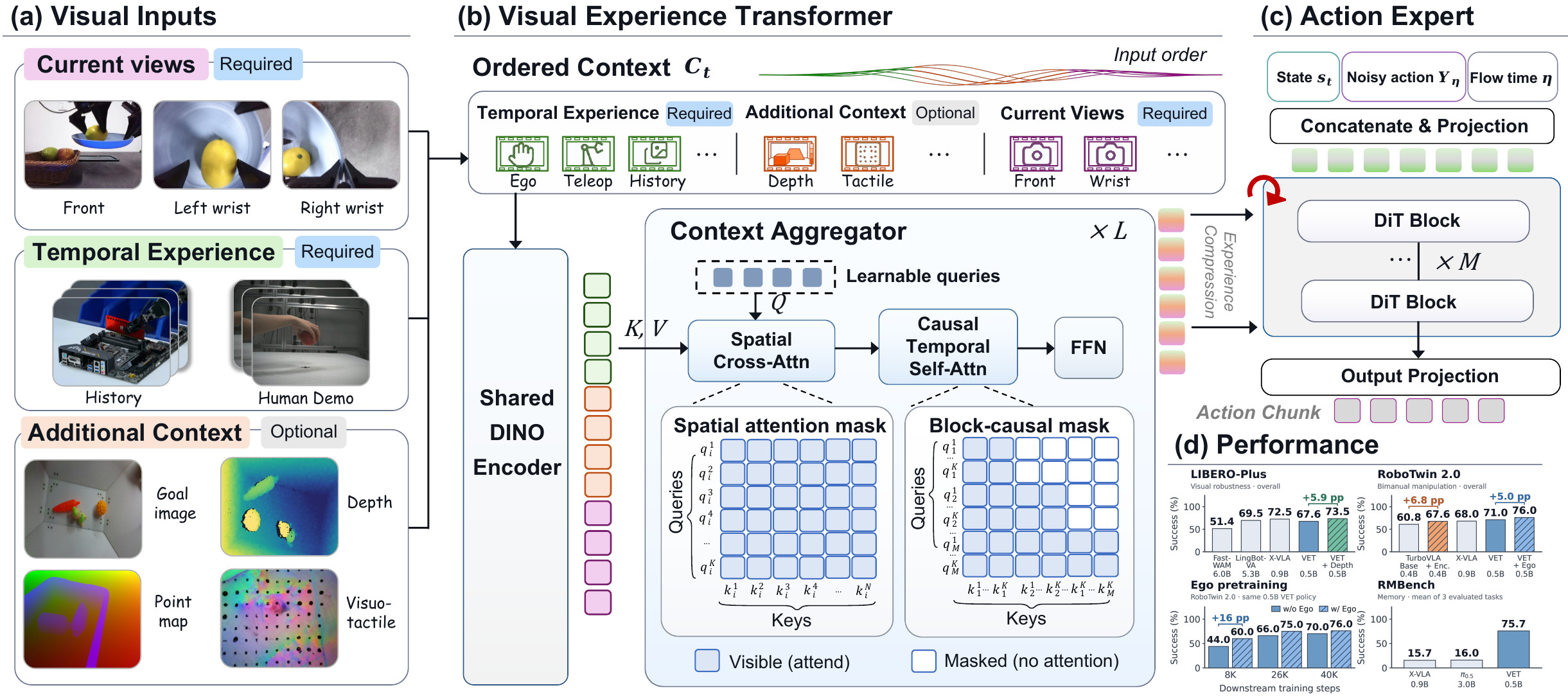}
    \vspace{-0.3in}
    \caption{\textbf{Overview of our framework.} 
    \textbf{(a) Visual Inputs:} At each decision step $t$, the policy takes required current multi-view observations ($O_t$), primary temporal video experience ($E_t$, comprising execution history, demonstrations, or both), and optional additional context ($B_t$, such as goal, depth, point-map, or visuotactile images). 
    \textbf{(b) Visual Experience Transformer (VET):} Inputs are serialized into an ordered visual context $C_t = E_t \mathbin{\Vert} B_t \mathbin{\Vert} O_t$, encoded per frame by a shared DINO backbone, and fused by a Context Aggregator alternating between per-frame spatial cross-attention and slot-wise block-causal temporal self-attention. 
    \textbf{(c) Action Expert:} Conditioned on the compressed visual tokens $Z_t$, current proprioceptive state $s_t$, and noise level $\eta$, a DiT-based action head iteratively denoises an $H$-step action chunk. 
    \textbf{(d) Performance:} Summary of preliminary empirical gains across benchmarks.}\vspace{-0.25in}
    \label{fig:overview}
\end{figure*}

Building generalist robot policies requires conditioning action generation on rich contextual cues, including task intent, scene geometry, and interaction dynamics. Visual experience natively preserves these cues across time, prior rollouts, and sensors, making it a natural medium for both specifying tasks and supplying richer execution context. Yet such experience is scattered across heterogeneous sources that often lack aligned action labels, while existing paradigms isolate each conditioning role into specialized pathways, hindering shared representation learning and scalable experience accumulation~\cite{feng2026humanvideosrobotmanipulation}.

Concretely, prior work exploits visual experience along distinct, role-specific axes: demonstration-conditioned policies for in-context imitation~\cite{zhou2026zero,li2026simpleicl}, goal-conditioned learning from target observations~\cite{lynch2020play}, video planners from predicted transitions~\cite{du2023unipi}, and memory-augmented policies from execution history~\cite{zhao2026momentmem}. Despite their differences, all rely on a shared understanding of object states, spatial relations, and interaction-induced scene dynamics. Rather than building specialized conditioning modules for each visual role, we reformulate action conditioning around a unified visual interface and a shared action-prediction objective across pretraining, post-training, and deployment, enabling heterogeneous visual experiences to accumulate into a reusable visuomotor control backbone and compose flexibly at inference.

To operationalize this interface, we serialize all task-relevant visual inputs at decision time into a sequential \emph{visual experience stream} (Fig.~\ref{fig:overview}a): (i) \emph{primary temporal experience}, consisting of video clips from a standalone demonstration, ongoing execution history, or both; (ii) optional \emph{additional image context} such as goal images, depth maps, or visuotactile readings; and (iii) the \emph{current camera observations}. By routing all elements through a unified visual pathway without role-specific encoders or context action labels, the policy reasons over demonstrations, history, auxiliary cues, and current views within a shared visual space, where a video segment's role is defined directly by its pairing with the target rollout: execution history when paired with its own future actions, or a demonstration when paired with another execution. Our central hypothesis is that \textit{supervising target action prediction through this unified visual interface induces visual interaction representations that transfer across diverse information sources and conditioning roles.}

To process heterogeneous, variable-length visual streams while preserving local spatial detail and causal temporal dependencies, we introduce the Visual Experience Transformer (VET, Fig.~\ref{fig:overview}b). At decision step $t$, we serialize the active visual experience stream into an ordered visual context $C_t$, which VET encodes per frame with a shared DINO backbone~\cite{simeoni2025dinov3} and fuses them via a causal context aggregator, allowing current observations to attend to prior context. Ordering demonstrations ahead of execution history supports streaming KV caching, enabling efficient rollout inference. Conditioning on $C_t$ and the target robot's current proprioceptive state $s_t$, our policy (Fig.~\ref{fig:overview}c) predicts an action chunk $A_t$ as $p_\theta(A_t \mid C_t, s_t)$, supervised solely by target-execution actions across pretraining and post-training.

To test this hypothesis, we evaluate our 0.5B VET-Policy across three complementary dimensions: (i) multi-task competence, perturbation robustness, and memory-dependent execution across standard and bimanual benchmarks; 
(ii) efficient downstream adaptation to demonstration-specified robot tasks and cross-architecture representation transfer, after pretraining with execution history as visual context; and (iii) robustness gains from integrating auxiliary depth images into the same visual stream without architectural changes.

In summary, our contributions are threefold:
\begin{itemize}
    \item \textbf{Unified Visual Conditioning Interface.} We reframe action conditioning around a visual interface that unifies primary temporal video experience, optional auxiliary images, and current views under a single action-prediction objective across pretraining, post-training, and deployment, without requiring context action labels or role-specific modules.

    \item \textbf{Visual Experience Transformer.} We propose an architecture that learns visual interaction representations via shared per-frame encoding and causal context aggregation under target-action supervision, while enabling efficient incremental inference through KV caching.

    \item \textbf{Preliminary Empirical Validation.} Our experiments demonstrate promising multi-benchmark performance and memory retrieval, improved perturbation robustness by feeding depth through the same visual interface, and efficient adaptation to demonstration-conditioned tasks and encoder transfer after history-conditioned pretraining.
\end{itemize}

\vspace{-0.08in}
\section{Related Work}
\label{sec:related_work}
\vspace{-0.05in}

\textbf{Task Specification Interfaces.}
Existing generalist policies specify tasks via natural language~\cite{pi05}, language-conditioned video dynamics~\cite{li2026causal,yuan2026fast}, multimodal prompts~\cite{jiang2023vima}, or structured spatial and motion commands~\cite{chen2026steerable}: language instructions leave fine-grained scene geometry and interaction dynamics implicit, while other interfaces tie task specification to predefined prompt or command schemas.
Instead, we specify tasks directly through visual experience, conveying task intent and desired outcomes via demonstrations, goal images, or predicted video frames within the same image stream as execution history and current views, decoupling low-level control from language supervision while remaining directly composable with upstream language-conditioned video generators.

\textbf{Pretraining from Human and Robot Experience.}
Prior work transfers cross-embodiment experience via visual representation pretraining or multi-embodiment policy pretraining. R3M and HRP learn visual representations from human videos for downstream policies using temporal and video--language objectives~\cite{nair2022r3m} or human affordance supervision~\cite{srirama2024hrp}. On the policy side, HPT shares a policy trunk across embodiments with surrogate actions derived from human hand motion~\cite{wang2024scaling}, whereas Octo trains on robot trajectories conditioned on language or future goal images from the same trajectory~\cite{team2024octo}. In contrast, VET uses a common visual interface across pretraining, post-training, and deployment, restricting training action supervision to the target execution so an unannotated video can serve as history or an independent demonstration. We evaluate transfer from history-conditioned egocentric pretraining to demonstration-specified robot tasks and test the pretrained visual encoder in another policy architecture.

\textbf{Context-Conditioned Policies.} 
Recent policies condition action generation on demonstration videos~\cite{jain2024vid2robot,zhou2026zero}, full sensorimotor trajectories of images, proprioception, and actions~\cite{fu2024context,ding2026contextflow}, or fast-weight execution memory~\cite{jiang2026robottt}. However, these designs typically bind visual context to a fixed semantic role or require per-frame action and proprioceptive labels throughout the context, restricting which experience sources can be combined. Our framework processes visual contexts through a unified causal visual pathway, where their roles emerge naturally from pairing with the target rollout, while keeping proprioception and action supervision strictly scoped to the target execution.

\vspace{-0.06in}
\section{Method}
\label{sec:method}
\vspace{-0.04in}

\subsection{Problem Definition and Notation}
\label{sec:problem_statement}

At decision step $t$, let $O_t=(I_t^1,\ldots,I_t^{V_t})$ denote the current camera observations across $V_t \geq 1$ views, and let $R_t$ denote the preceding visual experience drawn from the visual experience stream. To provide a unified conditioning interface, we serialize both into a single ordered \emph{visual context} sequence:
\begin{equation}
  C_t = R_t \mathbin{\Vert} O_t = (v_1,\ldots,v_{N_t}), \quad R_t = E_t \mathbin{\Vert} B_t,
  \label{eq:visual_context}
\end{equation}
where $\mathbin{\Vert}$ denotes concatenation, and $N_t = M_t + L_t + V_t$ is the total frame count. Specifically, $R_t$ comprises two structured components:
(i) \emph{Primary Temporal Experience ($E_t$, $M_t \ge 1$):} Video clips supplying temporal behavior or interaction context, instantiated from at least one of a standalone demonstration $D$ or the ongoing execution history $H_t$. When both are supplied, demonstrations precede execution history ($E_t = D \mathbin{\Vert} H_t$), preserving chronological order within each clip.
(ii) \emph{Optional Additional Context ($B_t$, $L_t \ge 0$):} Single-step auxiliary images such as goal images, depth maps, or visuotactile readings, placed after $E_t$ and immediately before $O_t$ to provide supplementary descriptions of the current scene or target state.
Despite combining multi-frame video clips ($E_t$) with single-step auxiliary and current views ($B_t, O_t$), every element $v_i \in C_t$ is formatted uniformly as a 2D image frame without modality-specific encoders or role tokens, enabling heterogeneous viewpoints, embodiments, and sensors to share a unified visual pathway.

Let $s_t \in \mathbb{R}^{d_s}$ denote the target robot's current proprioceptive state and $A_t=(a_t,\ldots,a_{t+H-1})\in\mathbb{R}^{H\times d_a}$ denote the target action chunk of horizon $H$ and action dimension $d_a$. Our Visual Experience Transformer (VET), parameterized by $(\phi,\psi)$, maps $C_t$ to contextualized visual representations $Z_t = F_{\phi,\psi}(C_t)$ via a shared per-frame image encoder $E_\phi$, followed by a causal sequence aggregator $G_\psi$. Conditioned on $Z_t$ and $s_t$, an action head parameterized by $\omega$ models the action-chunk distribution:
$p_\theta(A_t\mid C_t,s_t) = p_\omega(A_t\mid Z_t,s_t), \theta = (\phi,\psi,\omega)$,
where proprioceptive inputs $s_t$ and action supervision $A_t$ are strictly scoped to the target execution. Consequently, both $E_t$ and $B_t$ condition the policy through visual observations, remaining agnostic to the source embodiment and action space. This decoupling allows demonstrations in $E_t$ to be drawn freely from human videos, cross-embodiment robot datasets, or prior target-robot teleoperations or rollouts, while execution history is populated directly from earlier frames of the ongoing rollout.

\subsection{Visual Experience Transformer}
\label{sec:model_architecture}

\textbf{Per-Frame Patch Encoding.}
A shared DINO image encoder~\cite{simeoni2025dinov3} $E_\phi$ processes every image frame $v_i \in C_t$ independently, spanning the primary temporal video $E_t$, optional additional context $B_t$, and current views $O_t$, to extract spatial patch features $X_i = E_\phi(v_i) \in \mathbb{R}^{P_i \times d_v}$,
where $P_i$ is the number of patches and $d_v$ is the feature dimension. Retaining dense spatial tokens allows the downstream aggregator to selectively attend to fine-grained local cues, such as gripper--object contacts or supporting surfaces.

\textbf{Factorized Spatial--Temporal Attention.}
To compress and contextualize the sequence, the aggregator $G_\psi$ assigns a shared bank of $K$ learned query tokens $Q \in \mathbb{R}^{K \times d}$ (each a $d$-dimensional semantic slot) to every frame $v_i \in C_t$.
Each VET block alternates between spatial and temporal attention: within each frame, the $K$ query tokens cross-attend to its patch features $X_i$ and self-attend to one another; across the sequence, slot-wise causal self-attention allows each slot $k$ at position $i$ to attend only to slot $k$ at $j \le i$.


\textbf{Causal Conditioning and Streaming KV Cache.}
Ordering the visual context as $C_t = E_t \mathbin{\Vert} B_t \mathbin{\Vert} O_t$ aligns causal conditioning with the information hierarchy at decision step $t$: optional auxiliary images $B_t$ attend to the preceding temporal video $E_t$, and the terminal current views $O_t$ attend jointly to both $E_t$ and $B_t$, while earlier video tokens remain independent of subsequent inputs. Concatenating the output tokens $U_i \in \mathbb{R}^{K \times d}$ across all $N_t$ frames yields the unified visual representation for the action head:
\begin{equation}
  Z_t = U_1 \mathbin{\Vert} \cdots \mathbin{\Vert} U_{N_t} \in \mathbb{R}^{(N_t K) \times d}.
  \label{eq:context_encoding}
\end{equation}
A standard causal mask enforces this flow in parallel during training. At deployment, ordering demonstrations before execution history ($E_t = D \mathbin{\Vert} H_t$) maximizes key--value (KV) cache reuse: a standalone demonstration $D$ is encoded and cached once at the start of an episode, new execution history frames $H_t$ incrementally append their keys and values as the rollout progresses, and current-step inputs ($B_t \mathbin{\Vert} O_t$) query the cached video prefix without re-encoding earlier frames.

\subsection{Action Head}
\label{sec:action_head}

To model $p_\omega(A_t \mid Z_t, s_t)$, we employ a denoising transformer that generates an $H$-step action chunk conditioned on the contextualized visual tokens $Z_t$ and the target robot's current proprioceptive state $s_t$. Given a noisy action chunk $Y_\eta \in \mathbb{R}^{H \times d_a}$ at noise level $\eta$, the head constructs one input token per horizon step by combining linear projections of the noisy action, $s_t$, and a temporal embedding of $\eta$, augmented with a learned step-index positional embedding. Within each block, the $H$ action tokens apply bidirectional self-attention across the action horizon and cross-attention to $Z_t$, followed by a linear readout that predicts all $H$ action steps in parallel in the robot's normalized action space.

\subsection{Training and Deployment}
\label{sec:conditional_action_learning}

Both pretraining and post-training optimize the same action reconstruction objective over joint parameters $\theta = (\phi, \psi, \omega)$. Any human or robot trajectory can serve as a training target when proprioception and actions are expressed in the target representation. For a training sample $(C_t, s_t, A_t)$, let $\bar{A}_t \in \mathbb{R}^{H \times d_a}$ denote the normalized target action chunk, where $Z_t = F_{\phi,\psi}(C_t)$. Uniformly sampling a noise level $\eta \sim \rho$ on $[0, 1]$ and independent Gaussian noise $\epsilon \sim \mathcal{N}(0, I)$ of matching shape, we construct the interpolated input and minimize the reconstruction loss over valid action coordinates:
\begin{align}
  Y_\eta &= (1-\eta)\bar{A}_t + \eta\epsilon, \label{eq:action_prediction}\\
  \mathcal{L}(\theta)
    &= \mathbb{E}\!\left[
      \ell_{\mathrm{act}}\!\left(
        f_\omega(Y_\eta,\eta;Z_t,s_t),\,\bar{A}_t
      \right)\right].
  \label{eq:pairing_objective}
\end{align}
Here $f_\omega$ denotes the flow-matching action head parameterized by the denoising transformer, which takes $(Y_\eta, \eta)$ conditioned on $Z_t$ and $s_t$ to predict the target action chunk $\bar{A}_t$. The expectation is taken over training samples, noise levels, and noise realizations, and $\ell_{\mathrm{act}}$ measures reconstruction error using the metric appropriate to each action component, such as squared error on continuous coordinates and angular or masked loss on valid dimensions.

At deployment, policy parameters $\theta$ are frozen. At each decision step $t$, the policy forms the visual context $C_t = E_t \mathbin{\Vert} B_t \mathbin{\Vert} O_t$ from the temporal video experience $E_t$, any optional additional context images $B_t$, and the latest observation $O_t$. Conditioned on $Z_t = F_{\phi,\psi}(C_t)$ and current state $s_t$, the action head iteratively denoises an action chunk $\hat{A}_t$ from $\eta = 1$ to $\eta = 0$. The controller executes a prefix of $\hat{A}_t$, and the policy repeats from the updated $C_{t+1}$ and $s_{t+1}$, allowing demonstrations, history windows, or auxiliary images to be retained or updated seamlessly through the same interface.

\vspace{-0.03in}
\section{Experiments}
\label{sec:experiments}
\vspace{-0.02in}

Having formulated the unified visual experience stream $C_t = E_t \mathbin{\Vert} B_t \mathbin{\Vert} O_t$ and the complete \textbf{VET-Policy} (combining VET with the DiT action expert), we structure our empirical evaluation around three core research questions:

\begin{itemize}
    \item \textbf{RQ1:} Can our unified visual experience architecture handle diverse embodiments, horizon lengths, visual perturbations, and temporal memory demands effectively?
    \item \textbf{RQ2:} Do visual representations learned through our unified experience interface generalize and transfer effectively across heterogeneous data domains, downstream tasks, and policy architectures?
    \item \textbf{RQ3:} Does augmenting the unified visual stream with targeted auxiliary modalities ($B_t$) enhance specialized task performance without architectural modifications?
\end{itemize}

\vspace{-0.07in}
\subsection{Experimental Setup and Benchmarks}
\label{sec:setup}
\vspace{-0.01in}

Our VET-Policy contains 482M parameters in total ($\approx$0.5B), comprising a DINOv3-ViT-L image encoder (303.1M, 62.9\%), a 6-layer causal context aggregator (64.8M, 13.4\%), and a 16-layer DiT-based action head (114.3M, 23.7\%). We initialize the image encoder from DINOv3-ViT-L~\cite{simeoni2025dinov3} and randomly initialize all remaining components.
By default, models are trained directly from scratch on each downstream benchmark for 50K steps; only models explicitly labeled as Ego-Pretrained undergo an additional 50K-step cross-embodiment pretraining stage beforehand. We intentionally decouple pretraining from our main benchmark evaluations to isolate the intrinsic efficiency of our visual experience interface, demonstrating that VET-Policy achieves fast convergence and competitive performance without relying on heavy pretraining priors, while treating pretraining as an orthogonal scaling axis (explored in Section~\ref{sec:rq2}).

We evaluate VET-Policy on single-arm and bimanual manipulation benchmarks. \textsc{LIBERO}~\cite{liu2023libero} spans four single-arm manipulation suites—Spatial, Object, Goal, and the long-horizon \textsc{LIBERO-10}; 
\textsc{LIBERO-Plus}~\cite{fei25libero-plus} probes robustness under seven categories of observation, language, and initial-state perturbations; 
\textsc{RoboTwin 2.0}~\cite{chen2025robotwin} encompasses 50 challenging bimanual tasks requiring precise dual-arm coordination and multi-step execution; and 
\textsc{RMBench}~\cite{chen2026rmbench} targets early-evidence retrieval in bimanual manipulation, testing whether policies leverage previously observed object identities, locations, and poses.
For task specification without language, demonstration-conditioned training pairs each target trajectory with a random cross-scene demonstration of the same task, while evaluation tasks sample demonstrations from the training set. As visual context, execution history is extracted from the preceding 16 frames during ego pretraining and at fixed time intervals on \textsc{RMBench}.

\vspace{-0.06in}
\subsection{Multi-Benchmark Policy Evaluation (RQ1)}
\label{sec:rq1}
\vspace{-0.03in}

We evaluate our 0.5B policy across standard manipulation, environmental perturbations, and memory-intensive bimanual tasks. On \textsc{LIBERO} and \textsc{LIBERO-Plus} (Table~\ref{tab:libero_results}), VET-Policy achieves 93.5\% on \textsc{LIBERO} and 67.6\% overall on \textsc{LIBERO-Plus}. Because our policy specifies tasks through visual demonstrations rather than text instructions, it omits language inputs entirely under the \textsc{Language} perturbation setting, naturally avoiding linguistic phrasing shifts and achieving 94.0\%, alongside strong robustness under \textsc{Light} variations (91.5\%). On \textsc{RMBench} bimanual memory tasks (Table~\ref{tab:rmbench_results}), serializing temporal experience enables VET-Policy to reach 0.83 on \textsc{Rearrange}, 0.76 on \textsc{Put Back}, and 0.68 on \textsc{Swap}, markedly outperforming \textsc{X-VLA} and $\pi_{0.5}$, despite its smaller parameter scale.

\vspace{-0.15in}
\begin{table}[htbp]
    \centering
    \caption{\textbf{Performance and robustness comparison on \textsc{LIBERO} and \textsc{LIBERO-Plus} (\%)} across standard evaluation and seven perturbation dimensions. \textbf{Bold} and \underline{underline} denote best and second-best results.}\vspace{-0.1in}
    \label{tab:libero_results}
    \setlength{\tabcolsep}{3pt}
    \resizebox{\columnwidth}{!}{
    \renewcommand{\arraystretch}{1.3}
    \begin{tabular}{l c c cccccccc}
        \toprule
        \multirow{2}{*}{\raisebox{-0.3em}{\textbf{Method}}} & \multirow{2}{*}{\raisebox{-1.3em}{\shortstack{\textbf{Params.}\\\textbf{(B)}}}} & \multicolumn{1}{c}{\textbf{LIBERO}} & \multicolumn{8}{c}{\textbf{LIBERO-Plus}} \\
        \cmidrule(lr){3-3} \cmidrule(lr){4-11}
         & & \textbf{Overall} & \textbf{Camera} & \textbf{Robot} & \textbf{Language} & \textbf{Light} & \textbf{Background} & \textbf{Noise} & \textbf{Layout} & \textbf{Overall} \\
        \midrule
        X-VLA~\cite{zheng2025xvla}       & 0.9 & \underline{98.1} & 23.4 & \textbf{89.7} & 75.7 & \underline{88.2} & \textbf{96.0} & 62.7 & \underline{71.8} & \underline{72.5} \\
        Fast-WAM~\cite{yuan2026fast}    & 6.0   & 97.6 & 16.4 & 44.5 & 68.9 & 78.2 & 53.7 & 37.7 & 60.7 & 51.4 \\
        LingBot-VA~\cite{li2026causal}  & 5.3 & \textbf{98.5} & \textbf{40.9} & \underline{83.0} & 86.4 & 82.3 & 53.1 & \underline{64.4} & \textbf{76.2} & 69.5 \\
        \midrule
        \textbf{Ours} & 0.5 & 93.5 & 33.5 & 62.9 & \underline{94.0} & \textbf{91.5} & 68.3 & 57.8 & 65.2 & 67.6 \\
        \textbf{Ours (w/ Depth)} & 0.5 & 95.6 & \underline{36.8} & 68.6 & \textbf{94.9} & 87.3 & \underline{80.9} & \textbf{82.4} & 63.3 & \textbf{73.5} \\
        \bottomrule
    \end{tabular}
    }
\end{table}

\vspace{-0.18in}
\begin{table}[htbp]
    \centering
    \caption{\textbf{Performance comparison on \textsc{RMBench}} across three early-evidence retrieval tasks (success rate). \textbf{Bold} and \underline{underline} denote best and second-best results.}\vspace{-0.1in}
    \label{tab:rmbench_results}
    \setlength{\tabcolsep}{4.5pt}
    \renewcommand{\arraystretch}{1.1}
    \begin{tabular}{l c ccc}
        \toprule
        \multirow{2}{*}{\raisebox{-0.3em}{\textbf{Method}}} & \multirow{2}{*}{\raisebox{-1.3em}{\shortstack{\textbf{Params.}\\\textbf{(B)}}}} & \multicolumn{3}{c}{\textbf{RMBench}} \\
        \cmidrule(lr){3-5}
         & & \textbf{Rearrange} & \textbf{Put Back} & \textbf{Swap} \\
        \midrule
        X-VLA~\cite{zheng2025xvla}           & 0.9 & \underline{0.13} & \underline{0.18} & 0.16 \\
        $\pi_{0.5}$~\cite{pi05}     & 3.0 & \underline{0.13} & 0.11 & \underline{0.24} \\
        \midrule
        \textbf{Ours}   & 0.5 & \textbf{0.83}   & \textbf{0.76}   & \textbf{0.68}   \\
        \bottomrule
    \end{tabular}\vspace{-0.11in}
\end{table}

\vspace{-0.06in}
\subsection{Scaling Visual Experience Pretraining (RQ2)}
\label{sec:rq2}
\vspace{-0.03in}

To examine whether pretraining through our unified visual experience interface transfers across distinct embodiments, visual domains, and policy architectures, we pretrain our model on large-scale human demonstrations before adapting the downstream robot policy. Specifically, we leverage \textsc{VITRA}~\cite{11697552}, comprising 1,222,918 episodes (295.48 hours) of egocentric manipulation videos with reconstructed 3D MANO hand trajectories. Following HumanEgo~\cite{humanego2026}, we apply temporal smoothing and retarget the thumb--index pair into a virtual parallel-jaw gripper representation, extracting an $SE(3)$ end-effector pose and a normalized grasp scalar $g \in [0, 1]$.

\begin{table}[t]
    \centering
    \caption{\textbf{Transfer from history-conditioned pretraining to demonstration-specified \textsc{RoboTwin} adaptation and cross-architecture encoder transfer (\%)} across training checkpoints (8K, 26K, 40K) and overall success rate. \textbf{Bold} and \underline{underline} denote best and second-best results. Dashes denote unavailable results.}\vspace{-0.1in}
    \label{tab:robotwin_results}
    \setlength{\tabcolsep}{5pt}
    \renewcommand{\arraystretch}{1.2}
    \begin{tabular}{l c cccc}
        \toprule
        \multirow{2}{*}{\raisebox{-0.2em}{\textbf{Method}}} & \multirow{2}{*}[-0.15em]{\raisebox{-0.8em}{\shortstack{\textbf{Params.}\\\textbf{(B)}}}} & \multicolumn{4}{c}{\textbf{RoboTwin}} \\
        \cmidrule(lr){3-6}
         & & \textbf{8K} & \textbf{26K} & \textbf{40K} & \textbf{Overall} \\
        \midrule
        TurboVLA~\cite{xie2026turbovla} & 0.4 & -- & -- & -- & 61.0 \\
        X-VLA~\cite{zheng2025xvla} & 0.9 & -- & -- & -- & 68.0 \\
        $\pi_{0.5}$~\cite{pi05} & 3.0 & -- & -- & -- & 71.0 \\
        \midrule
        \shortstack[l]{TurboVLA\\\textbf{\scriptsize (w/ Cont.-PT. DINOv3-L)}} & \raisebox{0.4em}{0.4} & \raisebox{0.4em}{--} & \raisebox{0.4em}{--} & \raisebox{0.4em}{--} & \raisebox{0.4em}{68.0} \\
        \textbf{Ours} & 0.5 & \underline{44.0} & \underline{66.0} & \underline{70.0} & \underline{71.0} \\
        \textbf{Ours (Ego-Pretrained)} & 0.5 & \textbf{60.0} & \textbf{75.0} & \textbf{76.0} & \textbf{76.0} \\
        \bottomrule
    \end{tabular}\vspace{-0.2in}
\end{table}

Specifically, we evaluate whether pretraining our visual experience interface with \emph{execution history} on \textsc{VITRA}~\cite{11697552} transfers to downstream \emph{demonstration-conditioned} robot adaptation on \textsc{RoboTwin} 2.0 (2,500 trajectories across 50 tasks). During downstream post-training, the reference prefix $R_t$ is sampled from another demonstration of the same task in different scenes. As reported in Table~\ref{tab:robotwin_results}, pretraining on human visual experience yields considerable gains in both convergence speed and asymptotic performance. At the early 8K-step checkpoint, Ours (Ego-Pretrained) reaches a 60.0\% success rate, outperforming our from-scratch policy (Ours, 44.0\%) by +16.0\%. This advantage persists throughout training, reaching a peak of 76.0\% at 40K steps (vs. 71.0\% overall without pretraining). Notably, with only 8K fine-tuning steps, Ours (Ego-Pretrained) nearly matches the converged performance of standard TurboVLA (61.0\%) and achieves 76.0\% overall, surpassing $\pi_{0.5}$ (71.0\%) by +5.0\%, despite using one-sixth of the parameters.

Beyond our own policy architecture, the learned visual representations also transfer effectively to distinct policy backbones. When we replace TurboVLA's initial vision backbone with our continued-pretrained (w/ Cont.-PT.) DINOv3-L encoder, its downstream success rate jumps from 61.0\% to 68.0\% (+7.0\%), nearly matching the 0.9B-parameter X-VLA baseline while preserving its compact 0.4B footprint. Together, these results show that serializing human videos into our experience stream equips visual encoders with embodiment-agnostic priors that transfer across policy architectures.

\begin{figure}[t]
    \centering
    \includegraphics[width=\columnwidth]{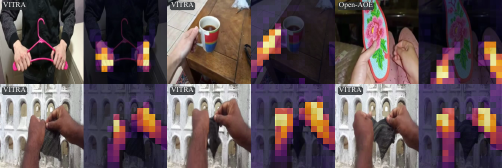}
    \vspace{-0.25in}
    \caption{\textbf{Patch-to-action sensitivity maps of our \texttt{DINOv3-ViT-L} encoder after continued pretraining on VITRA.} \textbf{Top:} Two frames from the in-domain VITRA dataset (left) and one frame from the out-of-domain Open-AoE dataset (right). \textbf{Bottom:} Three frames sampled from a single VITRA episode, illustrating temporally consistent focus on human hands during manipulation.}\vspace{-0.22in}
    \label{fig:attn_vis}
\end{figure}

To further understand how this pretraining shapes the underlying visual representations, we visualize patch-to-action sensitivity using normalized $\text{Gradient} \times \text{Activation}$ scores (Fig.~\ref{fig:attn_vis}), where warmer colors indicate stronger sensitivity of the predicted actions to local patch features.
Compared to the standard DINOv3-L backbone, our experience-pretrained representation concentrates sensitivity sharply on task-relevant end-effectors and contact boundaries while suppressing background clutter across in-domain VITRA~\cite{11697552} and out-of-domain Open-AoE datasets~\cite{Li2026OpenAoEAO}.

\vspace{-0.06in}
\subsection{Auxiliary Modality Integration (RQ3)}
\label{sec:rq3}
\vspace{-0.02in}

To test whether supplementary modalities integrate cleanly through the same visual pathway, we evaluate depth conditioning (Ours (w/ Depth)) on \textsc{LIBERO} and \textsc{LIBERO-Plus} (Table~\ref{tab:libero_results}). Adding depth as additional visual context raises \textsc{LIBERO} accuracy from 93.5\% to 95.6\% and lifts \textsc{LIBERO-Plus} overall performance from 67.6\% to 73.5\%, surpassing all baselines, including larger models such as \textsc{LingBot-VA} (5.3B, 69.5\%) and \textsc{X-VLA} (0.9B, 72.5\%). The largest gains occur under \textsc{Noise} (57.8\% $\to$ 82.4\%) and \textsc{Background} shifts (68.3\% $\to$ 80.9\%), confirming that geometric cues disambiguate visual clutter and observation noise without architectural changes.

\vspace{-0.04in}
\subsection{Ongoing and Planned Evaluation}
\label{sec:planned_experiments}
\vspace{-0.01in}

Building upon our unified visual experience framework, we outline three primary directions for future investigation:

\textbf{Scaling Data and Model Capacity.} Following our findings in RQ2, we plan to scale experience pretraining along both data and model dimensions. On the data side, we will expand pretraining volume in terms of total interaction hours by jointly curating large-scale egocentric human videos alongside multi-embodiment robot manipulation datasets. On the model side, we will scale capacity beyond our current 482M configuration, such as by  adopting larger DINO backbones and deeper context-aggregator and action-head architectures, to test whether larger models better absorb diverse cross-embodiment visual experience. By serializing heterogeneous trajectories into the same experience pathway, we aim to systematically characterize scaling laws across data hours, embodiment diversity, and model size, examining how joint scaling improves representation transfer and downstream sample efficiency.

\textbf{Enriching Supplementary Visual Contexts.} Extending the contextual conditioning explored in RQ1 and RQ3, we plan to incorporate richer spatial and physical modalities into the supplementary visual stream, specifically dense 3D pointmaps and high-resolution visuotactile readings. Integrating geometric pointmaps will disambiguate 3D spatial relationships and depth variations without architectural changes, while serializing visuotactile feedback will enable contact-rich, force-sensitive manipulation tasks where RGB observations alone suffer from occlusion or visual aliasing.

\textbf{Real-World Robot Evaluation and Deployment.} Finally, we are actively building a unified real-world robot infrastructure to validate strong, reliable performance across diverse physical manipulation tasks while supporting streaming, low-latency inference for fast closed-loop control. Beyond standard benchmarking, we plan to showcase novel interaction paradigms enabled by our unified visual experience interface, such as conditioning the policy directly on synthesized videos from generative world models or on-the-fly user demonstrations, and systematically evaluate its generalization across challenging out-of-distribution real-world scenarios.

\bibliographystyle{plainnat}

\bibliography{references}

\end{document}